%% file: main.tex
\documentclass{article}
\usepackage{ijcai27}

\usepackage{times}
\usepackage{soul}
\usepackage{url}
\usepackage[hidelinks]{hyperref}
\usepackage[utf8]{inputenc}
\usepackage[small]{caption}
\usepackage{graphicx}
\usepackage{amsmath}
\usepackage{amsthm}
\usepackage{amssymb}
\usepackage{booktabs}
\usepackage{algorithm}
\usepackage{algpseudocode}

\hypersetup{pdftitle={AutoCLS: Automated Transfer of Contrastive Learning Strategies Across Time Series Datasets}, pdfauthor={Junyu Ke, Zhichen Lai, Xu Cheng}}
\input{macros}

\title{\method: Automated Transfer of Contrastive Learning Strategies Across Time Series Datasets}

\author{Junyu Ke$^{1}$, Zhichen Lai$^{2,\ast}$, Xu Cheng$^{1,\ast}$
\affiliations
$^{1}$Tianjin University of Technology, China \qquad $^{2}$Fuzhou University, China}

\begin{document}

\setlength{\titlebox}{2in}
\maketitle
\begingroup
\renewcommand{\thefootnote}{\ensuremath{\ast}}
\makeatletter\let\@footnotetext\H@@footnotetext\makeatother
\footnotetext{Zhichen Lai and Xu Cheng are co-corresponding authors.}
\endgroup

\begin{abstract}
\input{sections/abstract}
\end{abstract}

\input{sections/introduction}
\input{sections/problem}
\input{sections/methodology}
\input{sections/experiments}
\input{sections/related_work}
\input{sections/conclusion}

\clearpage
\appendix
\input{sections/supp_method}

\bibliographystyle{named}
\bibliography{refs}

\end{document}

%% file: macros.tex
\usepackage{amsmath}
\usepackage{bm}
\usepackage{booktabs}
\usepackage{multirow}
\usepackage{xcolor}
\usepackage{array}
\usepackage{colortbl}
\usepackage{tikz}
\definecolor{viewbg}{HTML}{EFE8F7}

\newcommand{\method}{\textsc{AutoCLS}}
\newcommand{\Sp}{\mathcal{S}}
\newcommand{\Views}{\mathcal{V}}
\newcommand{\D}{\mathcal{D}}
\newcommand{\Tset}{\mathcal{T}}
\newcommand{\R}{\mathbb{R}}
\DeclareMathOperator*{\argmax}{arg\,max}
\DeclareMathOperator*{\argmin}{arg\,min}
\DeclareMathOperator{\softmax}{softmax}
\DeclareMathOperator{\cosim}{cos}

\AtBeginDocument{\ifdefined\proposition\else\newtheorem{proposition}{Proposition}\fi}

%% file: sections/abstract.tex
Contrastive learning can yield time series representations without labeled data. Its effectiveness depends on the contrastive strategy, including data augmentation, pair construction, loss function, and temperature. However, the best strategy varies across datasets.
Searching for a suitable strategy from scratch on every new dataset requires hundreds of pre-training runs and discards knowledge gained from previous searches.
Our key observation is that some strategy preferences are shared across datasets, while others, particularly those concerning input representations, are dataset-specific.
We present \method, a framework that automatically transfers contrastive strategy preferences across time series datasets.
\method{} extends the strategy space to include the input representation, such as a raw waveform or a spectrogram. We develop a Task-aware Contrastive Learning Strategy Comparator (T-CLSC). It learns a shared ranking of strategies and adjusts it according to the target dataset's similarity to source datasets and its preferences for different input representations.
For an unseen dataset, T-CLSC guides strategy search without retraining, and only a small set of candidates is validated on the training split.
\method{} achieves the highest average accuracy among nine methods on 29 UEA datasets and remains competitive on 128 UCR datasets. 
On five large-scale datasets, it improves the average accuracy from 0.810 for TS2Vec to 0.850.
It also requires 11--43$\times$ fewer encoder training iterations than AutoCL, which searches for strategies from scratch on each dataset.

%% file: sections/introduction.tex
\section{Introduction}
\label{sec:intro}

\begin{figure*}[t]
\centering
\begin{tikzpicture}
\node[inner sep=0pt,outer sep=0pt] (img) {%
\includegraphics[width=\textwidth]{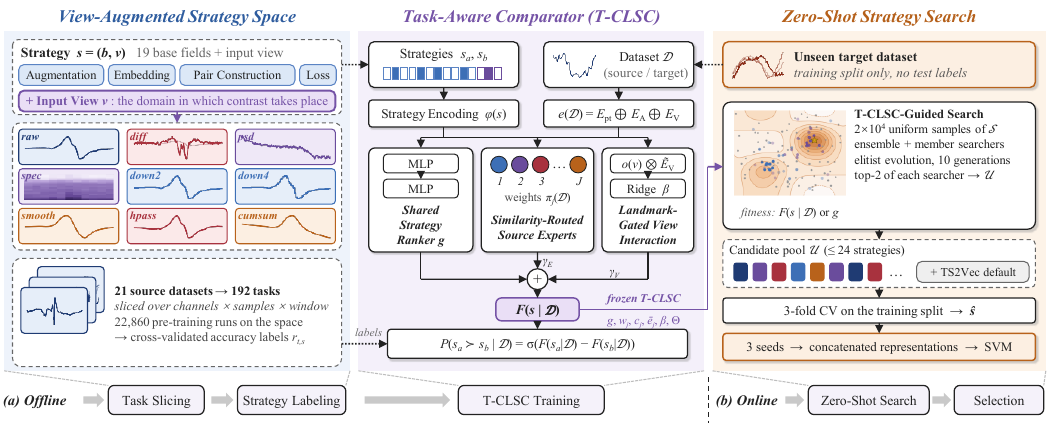}%
};
\input{figures/fig_overview_overlay}
\end{tikzpicture}
\caption{\method{} overview.
(a) Offline, once: strategies are labeled by pre-training runs on tasks sliced from 21 source datasets, and T-CLSC is trained on these labels and frozen.
(b) Online: conditioned on the descriptor $e(\D)$ of an unseen dataset, T-CLSC guides the search, and the proposals are validated on the training split.}
\label{fig:overview}
\end{figure*}

Clinical monitoring, bioacoustics, and wearable sensing~\cite{zheng2020chapman,stowell2022bioacoustics,bulling2014har} generate abundant time series, but labeling them is expensive when annotation requires domain experts.
Self-supervised learning therefore exploits abundant unlabeled data to learn reusable representations for downstream tasks~\cite{zhang2024sslsurvey}, and contrastive learning has become one of its most popular forms~\cite{oord2018cpc,chen2020simclr}: it pulls together positive pairs (e.g., augmented views of the same sample) in the embedding space and pushes apart those of different samples~\cite{franceschi2019tloss,tonekaboni2021tnc,eldele2021tstcc,yue2022ts2vec}.

The effectiveness of contrastive learning, however, hinges on its \emph{strategy}: how inputs are augmented, how embeddings are transformed, which samples form positive and negative pairs, and which loss, similarity function and temperature are used~\cite{jing2024autocl}.
No single strategy suits every dataset: a strategy that works well on human-activity recordings can be among the worst on EEG or audio~\cite{luo2023infots,jing2024autocl}.
Most methods nevertheless fix a single hand-designed strategy~\cite{tonekaboni2021tnc,eldele2021tstcc,yue2022ts2vec}, while learned augmentation methods~\cite{luo2023infots,zheng2024autotcl} leave the remaining components fixed.
Automated strategy search~\cite{jing2024autocl} adapts the whole strategy, but it searches every dataset from scratch and trains the encoder hundreds of times, which takes about ten hours on a single human-activity benchmark and scales with dataset size, becoming prohibitive at scale.
A fixed strategy is thus cheap but may not suit the dataset, whereas per-dataset search finds a suitable strategy at a high cost.
Moreover, what each search learns about strategies is discarded when moving to a new dataset; distilling past searches into one general-purpose strategy~\cite{jing2024autocl} keeps some of this knowledge but again applies the same strategy everywhere.
This raises the question of what can be reused from previous searches to find a tailored strategy for a new dataset without searching from scratch.

Previous searches reveal more than a single best strategy per dataset: they expose which strategies consistently outperform others and where rankings vary across datasets~\cite{luo2023infots,jing2024autocl}. We therefore reuse \emph{strategy preferences} learned on source datasets, but transferring them poses three challenges.

\begin{figure}[t]
\centering
\includegraphics[width=\columnwidth]{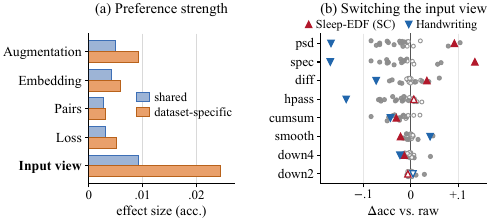}
\caption{Strategy preferences on 21 source datasets (192 tasks, 22{,}860 pre-training runs).
(a) Effect size of each strategy dimension, decomposed into shared and dataset-specific components.
(b) Accuracy change when only the input view is switched from \textsf{raw}; each marker is a source dataset, filled if the change exceeds two standard errors.}
\label{fig:motiv}
\end{figure}

First, \textbf{capturing both shared and dataset-specific strategy preferences is challenging}.
Figure~\ref{fig:motiv}(a) decomposes the preferences measured on 21 source datasets into these two parts: the shared part enables transfer while the dataset-specific part shows where adaptation is needed, so neither one ranking for all datasets nor a separate ranking per dataset is adequate.
The dataset-specific part is spread thinly over the 19 fields of existing strategy spaces but concentrates in the input representation on which contrast takes place, which these spaces do not include: converting the series into a spectrogram, with all other settings fixed, gains 0.13 on sleep EEG and loses 0.17 on handwriting (Figure~\ref{fig:motiv}(b)). These findings motivate jointly learning shared preferences and adapting the input representation to each dataset.

Second, \textbf{learning dataset-specific preferences from few sources is difficult}.
Labeling preferences requires costly pre-training runs, limiting the corpus to only a few dozen sources that are too few to learn how preferences depend on data characteristics.
A dataset embedding learned jointly with the predictor, as in task-conditioned performance predictors~\cite{lee2021metad2a,wu2024autoctspp}, then tends to degenerate into a code of the source's identity that does not transfer to new datasets (Section~\ref{sec:tclsc}).

Third, \textbf{preferences from dissimilar sources can misguide the search}.
A transfer method must therefore recognize when its dataset-specific knowledge applies and otherwise fall back to the preferences shared across datasets.

To address these challenges, we propose \method{}, a contrastive strategy search framework for time series that learns strategy preferences once from source datasets and reuses them for every new dataset (Figure~\ref{fig:overview}).
\method{} first constructs a \textbf{view-augmented strategy space}, in which a strategy also chooses the input view on which contrast takes place, e.g., the raw series, its spectrum or a spectrogram, and enriches 21 source datasets into 192 tasks by slicing across channels, sizes, and windows.
It then trains a \textbf{Task-aware Contrastive Learning Strategy Comparator (T-CLSC)}, which learns a ranking of strategies shared across datasets and adjusts it for each new dataset through source experts, weighted by their similarity to the target, and a view term driven by cheap measurements on the target.
The adjustment is calibrated on held-out sources so that it vanishes when it does not transfer.
Given an unseen dataset, \method{} searches the full space (over $10^{13}$ strategies) guided by T-CLSC, without retraining it, and validates at most 24 proposals (plus the TS2Vec default) on the training split.

Our main contributions are as follows:
\begin{itemize}
\item We propose \method{}, a framework that transfers contrastive strategy preferences, rather than a single strategy, across time series datasets.
It improves over the general-purpose strategy of AutoCL~\cite{jing2024autocl} from 0.702 to 0.737 on 29 UEA datasets (both with a single encoder) and needs 11--43$\times$ fewer encoder iterations than AutoCL's first stage alone on five large-scale datasets.
\item We design a space of more than $10^{13}$ strategies with an input-view dimension, on which the dataset-specific part of strategy preferences concentrates.
\item We propose T-CLSC, a zero-shot comparator that ranks strategies for unseen datasets without retraining, by adjusting a shared ranking with similarity-routed, source-calibrated terms.
\end{itemize}

Experiments show that \method{} obtains the highest average accuracy among nine methods on 29 UEA datasets, is competitive on 128 UCR datasets, while leading both archives on long series ($L\ge 700$). On five large-scale datasets, it improves over TS2Vec by 4.9\% relatively.

%% file: figures/fig_overview_overlay.tex
\pgfmathsetlengthmacro{\ovu}{\textwidth/860}
\definecolor{ovpurple}{HTML}{6F4BA6}
\definecolor{ovemph}{HTML}{C2410C}
\definecolor{ovpeach}{RGB}{252,239,226}
\definecolor{ovlav}{RGB}{244,240,250}
\begin{scope}[shift={(img.north west)}, x=\ovu, y=-\ovu, shift={(-342,-164)},
  every node/.style={inner sep=0pt, outer sep=0pt, anchor=base west}]
\fill[white] (665,169) rectangle (890,186);
\node[anchor=base, text=ovpurple] at (777,182) {\fontsize{9}{10}\selectfont\textbf{\textit{Task-aware Comparator (T-CLSC)}}};
\fill[white] (451,200) rectangle (617,214);
\node[text=ovemph] at (455,211.5) {\fontsize{8}{9}\selectfont\bfseries over 10\textsuperscript{13} strategies};
\fill[white] (432,395) rectangle (618,449);
\node at (436,417) {\fontsize{7}{8}\selectfont\bfseries 21 source datasets $\rightarrow$ 192 tasks};
\node at (436,434) {\fontsize{7}{8}\selectfont 22{,}860 labeled pre-training runs};
\fill[white] (653,288.5) rectangle (721,329.5);
\draw[black, line width=0.4pt, rounded corners=1.5pt] (656,300) rectangle (718,318);
\node[anchor=base] at (687,312.2) {\fontsize{7}{8}\selectfont MLP};
\fill[ovpeach] (990,218) rectangle (1140,233);
\node[text=black!65] at (992,228) {\fontsize{7}{8}\selectfont\textit{training split only, no test data}};
\fill[white] (1040,252) rectangle (1188,316);
\node at (1042,265) {\fontsize{7}{8}\selectfont\bfseries T-CLSC-Guided Search};
\node[text=ovemph] at (1042,284) {\fontsize{9}{10}\selectfont\bfseries over 10\textsuperscript{13} strategies};
\node at (1042,302) {\fontsize{7}{8}\selectfont evolutionary, no retraining};
\fill[white] (937,363.5) rectangle (1087,377);
\node at (939,374.5) {\fontsize{7}{8}\selectfont Candidate pool $\mathcal{U}$:~{\fontsize{8}{9}\selectfont\bfseries\textcolor{ovemph}{at most 24 strategies}}};
\fill[ovlav] (836,420.5) rectangle (904,432.8);
\end{scope}

%% file: sections/problem.tex
\section{Problem Formulation}
\label{sec:problem}

A contrastive strategy $s\in\Sp$ specifies the key design choices of contrastive pre-training: augmentation, embedding transformation, pair construction, loss function, and, in our space, the input view (Section~\ref{sec:space}).
A dataset $\D=(X^{tr},y^{tr},X^{te},y^{te})$ consists of $N^{tr}$ training and $N^{te}$ test series $x\in\R^{L\times C}$ of length $L$ with $C$ channels and class labels.
Under $s$, a fixed encoder architecture $f_\theta$ (the dilated convolutional network of TS2Vec~\cite{yue2022ts2vec}) is pre-trained on $X^{tr}$ without labels, with a budget that depends on the dataset size but not on $s$; an SVM fitted on the frozen representations of $(X^{tr},y^{tr})$ then gives the test accuracy $\mathrm{Acc}(s;\D)$ on $(X^{te}, y^{te})$~\cite{yue2022ts2vec}.

Given $J$ source datasets $\{\D_1,\dots,\D_J\}$ on which strategies can be evaluated offline, \emph{zero-shot strategy search} approximates, for an unseen target $\D$,
\begin{equation}
s^\star(\D)=\argmax_{s\in\Sp}\ \mathrm{Acc}(s;\D)
\label{eq:goal}
\end{equation}
using only the training split of the target and knowledge distilled offline from the sources.
Since the test accuracy is unavailable, a search guided by T-CLSC proposes a small candidate pool $\mathcal{U}(\D)\subset\Sp$, and the strategy is selected on the training split (Section~\ref{sec:search}),
\begin{equation}
\hat s(\D)=\argmax_{s\in\mathcal{U}(\D)\cup\{s_{\text{def}}\}}\ \mathrm{Acc}_{\text{cv}}\big(s;X^{tr},y^{tr}\big),
\label{eq:select}
\end{equation}
where $\mathrm{Acc}_{\text{cv}}$ is the 3-fold cross-validation accuracy and $s_{\text{def}}$ is the default strategy of TS2Vec.
The search is zero-shot because the comparator is never trained or fine-tuned on the target, which contributes only a descriptor of its training split.
The test split is never used for any decision (targets overlapping with the source pool are evaluated leave-one-source-out;  Section~\ref{sec:setup}).

%% file: sections/methodology.tex
\section{Methodology}
\label{sec:method}

\subsection{Overview of \method}
\label{sec:overview}

Since evaluating a strategy requires pre-training an encoder with it, \method{} separates acquiring knowledge about strategies from using it, so that this cost is not paid anew for every dataset (Figure~\ref{fig:overview}).
The \emph{offline} phase, performed once, defines a view-augmented strategy space (Section~\ref{sec:space}), labels strategies by pre-training runs on tasks sliced from source datasets (Section~\ref{sec:corpus}), and trains T-CLSC to predict which of the two strategies performs better on a given dataset (Section~\ref{sec:tclsc}). We then freeze T-CLSC for use on unseen datasets.
The \emph{online} phase, run for every unseen target on its training split only, conditions T-CLSC on the descriptor $e(\D)$ to guide evolutionary searches over the full space and validates the proposals by cross-validation (Section~\ref{sec:search}).

\subsection{View-Augmented Strategy Space}
\label{sec:space}

\begin{table}[t]
\centering
\footnotesize
\setlength{\tabcolsep}{3pt}
\renewcommand{\arraystretch}{1.05}
\begin{tabular}{@{}>{\raggedright\arraybackslash}p{1.47cm}>{\raggedright\arraybackslash}p{5.63cm}r@{}}
\toprule
\textbf{Dimension} & \textbf{Fields and options} & \textbf{Dim.}\\
\midrule
Augment. & resize, rescale, jitter, point mask, freq.\ mask, crop $\in\{0\,(\text{off}),0.1,\dots,0.95\}$; order (5) & 71\\
Embedding & jitter, mask $\in\{0,0.1,\dots,0.95\}$; norm $\in\{$none, LayerNorm, $\ell_2\}$ & 25\\
Pairs & instance; temporal, cross-scale (on/off); kernel$^\dagger\in\{0,2,3,5\}$, pooling$^\dagger\in\{$avg, max$\}$, adjacent$^\dagger$ (on/off) & 10\\
Loss & InfoNCE / triplet; dot / cosine / Euclidean; temperature $\in\{10^{-2},\dots,10^{2}\}$ & 10\\
\rowcolor{viewbg}
\textbf{Input view} & \textsf{raw}, \textsf{diff}, \textsf{psd}, \textsf{spec}, \textsf{down2}, \textsf{down4}, \textsf{smooth}, \textsf{hpass}, \textsf{cumsum} & 9\\
\midrule
Total & $\approx 2.5\times10^{13}$ strategies after gating and pruning & 125\\
\bottomrule
\end{tabular}
\caption{View-augmented strategy space. Shaded: added by \method; Dim.: encoding size. $^\dagger$Active only with temporal or cross-scale contrast.}
\label{tab:space}
\end{table}

\paragraph{Base dimensions.}
Following an existing taxonomy~\cite{jing2024autocl}, a strategy specifies 19 discrete fields in four dimensions: data augmentation, embedding transformation, contrastive pair construction and contrastive loss (Table~\ref{tab:space}).
The pooling fields of pair construction are active only when temporal or cross-scale contrast is switched on, and we prune four regions in which pre-training fails consistently: temperature 100; InfoNCE with temperature 10; triplet loss with temperature $\ge 10$; and triplet loss with Euclidean similarity, $\ell_2$ normalization and temperature $\ge 1$.

\paragraph{Input-view dimension.}
The base dimensions decide \emph{how} to contrast but not \emph{in which domain}, although different signals are best compared in different representations and spectral consistency is a useful contrastive signal~\cite{zhang2022tfc,woo2022cost,yang2022btsf}.
For example, a strategy may first convert an EEG signal into a spectrogram and then apply masking to it as data augmentation.
We therefore add a view dimension $\Views$ of nine deterministic per-sample transformations applied before pre-training: \textsf{raw}; \textsf{diff} (series and first difference as channels); \textsf{psd} (log power spectrum, frequency as time); \textsf{spec} (log short-time Fourier power); \textsf{down2}, \textsf{down4} (piecewise aggregate approximation); \textsf{smooth} (moving average); \textsf{hpass} (series minus moving average); and \textsf{cumsum} (cumulative sum of the mean-removed series). Each view is standardized per channel with training-split statistics.

\paragraph{Encoding.}
A strategy $s=(b,v)$ with base fields $b$ and view $v\in\Views$ is encoded as $\varphi(s)=[\varphi_{\text{base}}(b);o(v)]\in\{0,1\}^{125}$: one indicator per level of every base field (one for binary fields, all-zero for inactive gated fields; 116 dimensions) followed by a one-hot view indicator $o(v)$; per-level encoding captures non-monotone effects of strength levels.

\subsection{Source Task Corpus}
\label{sec:corpus}

We use $J=21$ public classification datasets as sources, covering human activity, ECG, EEG, sleep, audio, motion, traffic, shape outlines and appliance signals.
To enlarge this small corpus, every source is sliced with an orthogonal-array design OA$(16,4^3)$, i.e., 16 balanced combinations of four levels of the channel subset, the number of training samples and a contiguous time window of length at least 50; each source contributes 8 or 16 slices, which yields $|\Tset|=192$ tasks of the same domain but different dimensionality, size and temporal extent.
On every task $t$, we evaluate the same 30 \emph{shared} strategies (two seeds) and 20 task-specific \emph{random} strategies (one seed); the label $r_{t,s}$ is the stratified 5-fold cross-validation accuracy within the task, and $s$ \emph{fails} on $t$ if $r_{t,s}$ does not exceed the accuracy of a randomly initialized encoder and is \emph{usable} otherwise.
For the view dimension, the four best shared strategies are paired with each of the eight non-raw views, forming \emph{view twins} that differ only in the view, and four random strategies receive one or two random non-raw views (7{,}589 runs in total).
The raw accuracies $r_{t,s}$ define the pairwise labels of the Shared Strategy Ranker (Eq.~\eqref{eq:weight}), and their within-task standardization $z_{t,s}=(r_{t,s}-\mu_t)/\sigma_t$, with mean $\mu_t$ and standard deviation $\sigma_t$, is the target of the dataset-specific terms and their calibration.

\subsection{Task-aware Comparator (T-CLSC)}
\label{sec:tclsc}

T-CLSC predicts which of two strategies yields the higher accuracy on a given dataset, rather than the accuracy itself.
Accuracy levels are not comparable across datasets: on our source tasks, the task alone explains 92\% of the label variance, whereas the strategies on a task differ by a median standard deviation of only 0.05, so a regressor would mostly fit dataset difficulty.
Pairwise labels capture the order within a dataset, which is all the search needs, can be weighted by their reliability and accommodate failed runs.
T-CLSC follows three principles that address the challenges of Section~\ref{sec:intro}:
(P1) \emph{share what is shared}: the part of every preference that holds across datasets (Figure~\ref{fig:motiv}(a)) is learned from all source tasks jointly;
(P2) \emph{route, do not embed}: the dataset descriptor only weights sources and gates views, since with a few dozen sources a jointly learned dataset embedding~\cite{lee2021metad2a,wu2024autoctspp} degenerates into an identity code that is uninformative for held-out sources (in our pilot study with 17 sources, it brought no significant gain on held-out sources, $p=0.65$);
(P3) \emph{calibrate across sources}: dataset-specific adjustments are weighted according to their ranking performance on held-out sources.

\paragraph{Dataset descriptor.}
T-CLSC is conditioned on a descriptor $e(\D)=E_{\text{pt}}\oplus E_{\text{A}}\oplus E_{\text{V}}$ computed from the training split only: $E_{\text{pt}}$ is the mean window representation of a small TS2Vec encoder pre-trained on the data, $E_{\text{A}}$ contains 25 mechanism statistics, e.g., how much label information survives transformations aligned with the strategy fields, and $E_{\text{V}}$ contains 17 view \emph{landmarks}.
Landmarking describes a dataset by the performance of cheap learners on it~\cite{pfahringer2000landmarking}; our landmarks, computed for source tasks in the same way, are the leave-one-out 1-NN accuracy under each of the nine views, normalized to $(\mathrm{acc}-c)/(1-c)$ with the majority-class rate $c$, and the gain of each non-raw view over \textsf{raw}, which indicate how much class information each view preserves.

\paragraph{Formulation.}
For a dataset $\D$ and two strategies $s_a,s_b$, T-CLSC outputs
\begin{equation}
P(s_a\succ s_b\mid\D)=\sigma\big(F(s_a\mid\D)-F(s_b\mid\D)\big),
\label{eq:pairwise}
\end{equation}
where the task-aware score
\begin{equation}
F(s\mid\D)=g\big(\varphi(s)\big)+\gamma_E\,h_E(s\mid\D)+\gamma_V\,h_V(s\mid\D)
\label{eq:total}
\end{equation}
fuses what is good on all datasets (the Shared Strategy Ranker $g$, P1), what is good on similar datasets (the Similarity-Routed Source Experts $h_E$, P2), and what the target's own data reveal about input views (the Landmark-Gated View Interaction $h_V$).
Since every strategy is scored independently, $F$ can be evaluated on millions of strategies during search.

\paragraph{Shared Strategy Ranker.}
The ranker $g$ is an MLP on $\varphi(s)$, trained first with Eq.~\eqref{eq:pairwise} applied to $g$ on ordered strategy pairs within each source task.
Since single-run accuracy differences are noisy, the label $y_{ab}=\mathbf{1}[r_{t,a}>r_{t,b}]$ of two usable strategies is weighted by its reliability,
\begin{equation}
\omega_{ab}=\min\!\Big(\frac{|r_{t,a}-r_{t,b}|}{2\,\hat\sigma\sqrt{1/n_a+1/n_b}},\,1\Big),
\label{eq:weight}
\end{equation}
where $\hat\sigma=0.02$ is a single-run noise level shared by all tasks and $n_a,n_b$ are the numbers of seeds behind the two labels; a pair with one failed strategy favors the usable one with weight $0.25$, and pairs of two failed strategies are dropped.
Since view labels exist mostly for strong base strategies, all ordered view-twin pairs are added, with a total weight per task four times that of the ordinary pairs, so that view effects are identified within the same base strategy.

\paragraph{Similarity-Routed Source Experts.}
Let $\hat z_t(s)$ be the within-task standardized ranker output on source task $t$; the residual $\rho_{t,s}=z_{t,s}-\hat z_t(s)$ is the preference of task $t$ that the ranker does not capture.
For every source $j$, a ridge regression on the residuals of the tasks $\Tset_j$ derived from $j$ gives an expert
\begin{equation}
\begin{aligned}
(w_j,c_j)=\argmin_{w,c}\ &\sum_{t\in\Tset_j}\sum_{s}\big(\rho_{t,s}-w^\top\varphi(s)-c\big)^2\\
&+\alpha_w\|w\|_2^2 .
\end{aligned}
\label{eq:expert}
\end{equation}
For a dataset $\D$, the descriptor routes between these experts through similarity weights
\begin{equation}
\pi_j(\D)=\softmax_j\!\big(\cosim(e(\D),\bar e_j)/\tau\big),
\label{eq:pi}
\end{equation}
where $\bar e_j$ is the mean descriptor of the tasks of source $j$, and with the centered weights $\tilde\pi_j=\pi_j-1/J$ the mixture is
\begin{equation}
h_{E}(s\mid\D)=\textstyle\sum_{j=1}^{J}\tilde\pi_j(\D)\,\big(w_j^{\top}\varphi(s)+c_j\big).
\label{eq:hE}
\end{equation}
Centering removes the average expert, which would otherwise act as a global correction shared by all datasets.

\paragraph{Landmark-Gated View Interaction.}
The source experts draw on the preferences of similar datasets. We additionally assess each input view directly on the target dataset using 1-NN accuracy. The standardized view landmarks $\tilde E_{\text{V}}$ gate the view indicator,
\begin{equation}
h_V(s\mid\D)=\mathrm{vec}\big(o(v)\,\tilde E_{\text{V}}(\D)^\top\big)^\top\beta ,
\label{eq:hV}
\end{equation}
where $\beta$ is fitted by ridge regression (penalty $\alpha_V$) on the residuals $\rho$ of all source tasks.
Since $\tilde E_{\text{V}}$ has zero mean over the source tasks and the design has no intercept, $h_V$ cannot favor a view for all datasets; it can only reorder views according to the dataset's landmarks.
Apart from the scalars $\tau$, $\gamma_E$ and $\gamma_V$, the $|\Views|\cdot 17$ entries of $\beta$ are the only parameters that act on the descriptor.

\paragraph{Transfer-Calibrated Fusion.}
We train $M=10$ members with different seeds, each with its own ranker and experts, and the ensemble score $\bar F$ averages the member scores $F_1,\dots,F_M$, each standardized over a uniform sample of the space.
The fusion parameters $\Theta=(\gamma_E,\gamma_V,\tau,\alpha_w,\alpha_V)$ are calibrated by an inner leave-one-source-out loop: for each training source, the experts and $\beta$ are refitted on the remaining sources, and $\Theta$ maximizes the mean Spearman correlation between $F$ and $z_{t,\cdot}$ on the held-out source's tasks, with ties broken towards smaller $\gamma_E+\gamma_V$.
Since the grid includes $\gamma_E=\gamma_V=0$, calibration can retain the shared ranker alone when the adjustments do not improve the mean ranking performance across held-out sources (P3). The construction guarantees the following properties, which follow directly from Eqs.~\eqref{eq:pairwise}--\eqref{eq:hV}.

\begin{proposition}
\label{prop:tclsc}
For every member and every dataset $\D$:
(i) $P(s_a\succ s_b\mid\D)=1-P(s_b\succ s_a\mid\D)$, and the induced preference is transitive;
(ii) if $\pi(\D)$ is uniform and $\tilde E_{\text{V}}(\D)=0$, then $F(s\mid\D)=g(\varphi(s))$ for all $s$, i.e., T-CLSC reduces exactly to the Shared Strategy Ranker.
\end{proposition}

\subsection{Zero-Shot Strategy Search}
\label{sec:search}

\paragraph{T-CLSC-guided evolutionary search.}
T-CLSC separates good from poor strategies reliably but is less accurate among good ones, and a single searcher tends to exploit its errors, so \method{} pools the proposals of several searchers.
Starting from $K_s=20{,}000$ valid strategies drawn uniformly from the pruned space, each \emph{searcher}---the ensemble score $\bar F$ or the score $F_m$ of one of the first five members---is run with two fitnesses, the full score $F$ and the Shared Strategy Ranker $g$ alone ($\gamma_E=\gamma_V=0$), so that the pool contains both generally strong and target-favored strategies.
Each of the twelve runs is an elitist evolutionary search that starts from the top $K_p=10$ samples and, for 10 generations, adds $K_p$ offspring by uniform crossover (probability 0.8) or by resampling one field or the view (probability 0.2) and keeps the best $K_p$; its two best strategies enter the candidate pool $\mathcal{U}$, so $|\mathcal{U}|\le 24$.

\paragraph{Selection and seed ensembling.}
Every candidate in $\mathcal{U}$ and the default $s_{\text{def}}$ are evaluated by 3-fold stratified cross-validation on $(X^{tr},y^{tr})$ (Eq.~\eqref{eq:select}), with folds grouped by subject when the official split is; in each fold, an encoder is pre-trained on the other two folds, so validation series are never seen during pre-training.
The candidate with the highest cross-validation accuracy is selected (ties broken by $\bar F$) and replaced by $s_{\text{def}}$ only if the default is strictly better; when $N^{tr}<30$, \method{} returns $s_{\text{def}}$ directly.
The selected strategy is pre-trained with three seeds, and the $\ell_2$-normalized representations of the three encoders are concatenated for the SVM to reduce variance.

%% file: sections/experiments.tex
\section{Experiments}
\label{sec:exp}

\input{tables/table_len_groups}

\begin{table}[t]
\centering
\footnotesize
\setlength{\tabcolsep}{2.0pt}
\begin{tabular}{@{}lrrrccc@{}}
\toprule
Dataset & \#Train & $L$ & $C$ & TS2Vec$^\dagger$ & InfoTS$^\ddagger$ & \method\\
\midrule
Sleep-EDF (ST) & 32{,}837 & 3{,}000 & 1 & 0.637 & 0.595 & \textbf{0.675}\\
Chapman & 8{,}516 & 1{,}000 & 12 & 0.869 & 0.786 & \textbf{0.926}\\
Opportunity & 12{,}184 & 100 & 113 & \textbf{0.825} & 0.814 & \textbf{0.825}\\
CornellWhale & 24{,}000 & 4{,}000 & 1 & 0.806 & 0.766 & \textbf{0.890}\\
FruitFlies & 27{,}614 & 5{,}000 & 1 & 0.913 & 0.894 & \textbf{0.932}\\
\midrule
Avg.\ ACC & & & & 0.810 & 0.771 & \textbf{0.850}\\
\bottomrule
\end{tabular}
\caption{Accuracy on five large-scale datasets ($L$: length, $C$: channels). $^\dagger$Reproduced in our pipeline. $^\ddagger$Official code and released configuration; collapses to the majority class on CornellWhale.}
\label{tab:ext}
\end{table}

\subsection{Experimental Setup}
\label{sec:setup}

\paragraph{Datasets.}
Following prior work~\cite{yue2022ts2vec,luo2023infots}, we evaluate on all 128 univariate datasets of the UCR archive~\cite{dau2019ucr} and on 29 multivariate datasets of the UEA archive~\cite{bagnall2018uea} (all except the largest, InsectWingbeat) with their official splits.
We add five large-scale datasets outside the archives, on which per-dataset search is most expensive: EEG sleep staging (Sleep-EDF (ST)~\cite{kemp2000sleepedf}), 12-lead ECG rhythm classification (Chapman~\cite{zheng2020chapman}), and human activity recognition and bioacoustics from MONSTER~\cite{dempster2025monster} (Opportunity, CornellWhale and FruitFlies), with 8.5k--33k training series of length 100--5,000 (Table~\ref{tab:ext}). The MONSTER datasets use fold 0 of the predefined splits as the test set; Sleep-EDF (ST) is split by subject and Chapman stratified by class, with one fifth held out for testing.

The 21 source datasets comprise ten UEA, seven UCR and four other datasets.
Targets that are sources or share their recordings (e.g., FordB and FordA; 35 of the 157 archive datasets) are evaluated with T-CLSC retrained without that source; no large-scale dataset is a source, and Sleep-EDF (ST) shares only the recording setup of the Sleep-EDF (SC) source.

\paragraph{Baselines.}
We compare with TS2Vec~\cite{yue2022ts2vec}, InfoTS$_s$~\cite{luo2023infots} (InfoTS whose augmentation meta-learner uses the training labels), T-Rep~\cite{fraikin2024trep} (UEA only), T-Loss~\cite{franceschi2019tloss}, TS-TCC~\cite{eldele2021tstcc}, TNC~\cite{tonekaboni2021tnc}, TST~\cite{zerveas2021tst} and 1-NN with dynamic time warping (DTW)~\cite{berndt1994dtw}.
On UCR and UEA, baseline results are taken from the original papers~\cite{luo2023infots,fraikin2024trep}, which use the same splits and SVM protocol.
On the large-scale datasets, which have no published results, we run TS2Vec in our pipeline with its default strategy, read out like \method{} with three concatenated encoders, and InfoTS with the authors' code and their only released configuration.

\paragraph{Implementation details.}
All strategies share the encoder of TS2Vec (ten residual blocks of dilated convolutions, width 64, 320-dimensional output) and its training recipe (batch size 8, learning rate $10^{-3}$, 200 or 600 iterations depending on the dataset size); representations are max-pooled over time and classified by an RBF SVM whose penalty is cross-validated on the training split~\cite{yue2022ts2vec}.
\method{} reports the accuracy of the three-seed concatenated representation (Section~\ref{sec:search}); ties in ranks are averaged; all experiments run on NVIDIA RTX 4090 GPUs.

\begin{figure}[t]
\centering
\includegraphics[width=\columnwidth]{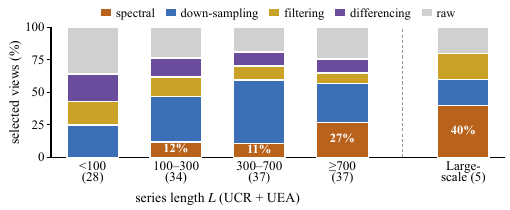}
\caption{Input views selected by \method{} on the 136 archive datasets with $N^{tr}\ge30$, grouped by series length $L$ (number of datasets in parentheses), and on the five large-scale datasets. Numbers: share of spectral views (\textsf{psd}, \textsf{spec}).}
\label{fig:views}
\end{figure}

\subsection{Main Results}
\label{sec:main}

\paragraph{Overall comparison.}
On UEA, \method{} achieves the highest average accuracy among the nine methods (0.742, vs.\ 0.738 for InfoTS$_s$ and 0.712 for TS2Vec; Table~\ref{tab:len}) and the second-best average rank; a Wilcoxon signed-rank test shows that it significantly outperforms TS2Vec (18 wins / 8 losses, $p=0.012$) and T-Rep (22/7, $p=0.017$) and is on par with InfoTS$_s$ (13/15, $p=0.88$).
On UCR, its average accuracy (0.839) lies between those of InfoTS$_s$ (0.841) and TS2Vec (0.836); it ties with TS2Vec in wins (55/56) and trails InfoTS$_s$ (39/76, $p=0.011$), a gap concentrated on short series.

\paragraph{Readout and tailored ranking.}
Since the published archive baselines use one encoder, we also run the TS2Vec strategy in our pipeline with the same three concatenated encoders.
\method{} outperforms it on UCR (0.839 vs.\ 0.826, 50 wins / 24 losses, $p=0.006$) and on UEA (0.742 vs.\ 0.707, 22/5, $p=0.002$).
With a single encoder, the general-purpose strategy that AutoCL distills from its searches~\cite{jing2024autocl} reaches 0.702 on UEA, well below the 0.737 of \method{} (20/7, $p=0.016$), so transferring preferences is more effective than transferring a single strategy.

\paragraph{The advantage grows with series length and dataset size.}
On long series ($L\ge 700$), \method{} attains the best average accuracy on both archives (Table~\ref{tab:len}), 0.029 above TS2Vec on UCR and 0.052 above it on UEA, where it outperforms TS2Vec on every dataset ($p=0.016$).
InfoTS$_s$ is better on shorter series, clearly on UCR (0.871 vs.\ 0.856) and slightly on UEA (0.764 vs.\ 0.757), which accounts for its overall advantage.
On UCR the difference to InfoTS$_s$ also grows with the number of training series (Spearman correlation 0.21, $p=0.018$), and on the 51 datasets with at least 100 training series of length at least 300, \method{} is ahead by 0.032 on average.
The selected views reflect this (Figure~\ref{fig:views}): spectral views, which expose the frequency content of long recordings, are chosen on none of the datasets with $L<100$, on 27\% of those with $L\ge700$ (trend $p=0.001$) and on two of the five large-scale datasets.

\paragraph{Large-scale datasets.}
Table~\ref{tab:ext} confirms this trend at scale: \method{} outperforms InfoTS on all five datasets and TS2Vec on four, tying on Opportunity, where the validation retained the TS2Vec strategy.
On the four long datasets, the gains over TS2Vec (+0.019 to +0.084) come with non-raw views unavailable in existing strategy spaces (\textsf{spec} on CornellWhale and Sleep-EDF (ST), \textsf{down2} on Chapman, \textsf{hpass} on FruitFlies).

\subsection{Ablation Study}
\label{sec:ablation}

\input{tables/table_abl6}

We remove one component at a time and keep everything else unchanged: \emph{w/o $\Views$} searches the raw view only, i.e., the 19 base fields alone; \emph{$g$ only} uses the Shared Strategy Ranker as the only fitness and takes the four best strategies of each searcher ($|\mathcal{U}|\le 24$); \emph{w/o $h_E$} and \emph{w/o $h_V$} set $\gamma_E=0$ or $\gamma_V=0$ and recalibrate the rest of $\Theta$.

\paragraph{Choice of datasets.}
The task-aware terms intervene only where they transfer: on more than half of the 99 archive datasets on which we evaluated the $g$-only variant, both versions reach the same accuracy.
Since averages over such datasets would conceal the role of each component, Table~\ref{tab:ablation} uses six datasets on which task awareness changes the outcome, fixed before the variants w/o $\Views$ and w/o $h_V$ were run: five archive datasets on which $g$ alone is at least 0.01 less accurate, preferring larger ones (PEMS-SF, SelfRegulationSCP2 (SCP2), EthanolConcentration (Ethanol), Worms and Ham), and FruitFlies, the only large-scale dataset on which both $g$ alone and removing $h_E$ lower the accuracy.

\paragraph{Effect of input views.}
Restricting the search to the raw view causes the largest drop (0.071) across the six datasets. On all six datasets \method{} selects a non-raw view (\textsf{spec} on SCP2, Ethanol and Worms, \textsf{psd} on PEMS-SF, \textsf{down2} on Ham, \textsf{hpass} on FruitFlies), which the base fields alone cannot express.

\paragraph{Both task-aware terms contribute and complement each other.}
With the Shared Strategy Ranker alone, the average accuracy drops by 0.063; removing only the source experts or only the view interaction costs 0.043 and 0.031 (the latter lowers the accuracy on four of the six datasets).
Each term alone thus recovers part of the gap (0.032 for $h_E$, 0.020 for $h_V$), and together they recover more than the sum; on PEMS-SF and FruitFlies, removing either term leads to the same alternative strategy, so the selected strategy requires both.

\subsection{Efficiency}
\label{sec:efficiency}

\begin{figure}[t]
\centering
\includegraphics[width=\columnwidth]{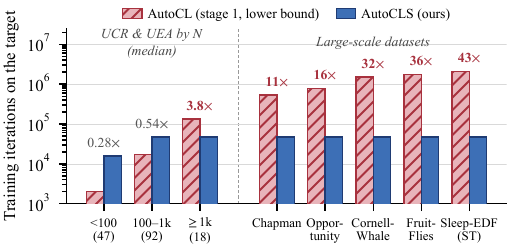}
\caption{Encoder training iterations on the target dataset (log scale; $N$: number of training series). Numbers above the bars: AutoCL / \method.}
\label{fig:cost}
\end{figure}

Since AutoCL~\cite{jing2024autocl} has no public implementation and uses the same encoder, Figure~\ref{fig:cost} compares encoder training iterations on the target: for AutoCL only its first stage (500 reinforcement-learning steps of one epoch, batch size 8), a lower bound, and for \method{} every target-side run (descriptor, candidates $\times$ folds, three final runs).
The cost of AutoCL grows linearly with the dataset size, whereas that of \method{} is almost constant: it is 11--43$\times$ lower on the large-scale datasets and 3.8$\times$ lower (median) on archive datasets with $N\ge1{,}000$, but exceeds the lower bound of AutoCL on small datasets (0.75$\times$ over all 157 archive datasets).
Unlike the steps of AutoCL, these runs can be parallelized, and the source corpus (22{,}860 runs) is built once.

%% file: tables/table_len_groups.tex
\begin{table*}[t]
\centering
\footnotesize
\setlength{\tabcolsep}{4.2pt}
\begin{tabular*}{\textwidth}{@{\extracolsep{\fill}}lrccccccccc@{}}
\toprule
\multicolumn{11}{@{}l}{\textit{(a) 128 UCR datasets}}\\
\midrule
Series length & \#Data & \method & InfoTS$_s$ & TS2Vec & T-Loss & TS-TCC & TNC & TST & DTW & \\
\midrule
$L<700$ & 96 & 0.856 & \textbf{0.871} & \underline{0.863} & 0.838 & 0.796 & 0.792 & 0.667 & 0.767 & \\
$L\ge 700$ & 32 & \textbf{0.787} & 0.751 & \underline{0.758} & 0.715 & 0.645 & 0.671 & 0.554 & 0.612 & \\
\cmidrule(lr){1-11}
All & 128 & \underline{0.839} & \textbf{0.841} & 0.836 & 0.806 & 0.757 & 0.761 & 0.639 & 0.729 & \\
\midrule
Avg.\ rank & 128 & 2.883 & \textbf{2.090} & \underline{2.785} & 4.480 & 5.230 & 5.344 & 7.074 & 6.113 & \\
\midrule
\multicolumn{11}{@{}l}{\textit{(b) 29 UEA datasets}}\\
\midrule
Series length & \#Data & \method & InfoTS$_s$ & TS2Vec & T-Rep & T-Loss & TS-TCC & TNC & TST & DTW\\
\midrule
$L<700$ & 22 & \underline{0.757} & \textbf{0.764} & 0.735 & 0.742 & 0.694 & 0.704 & 0.695 & 0.651 & 0.677\\
$L\ge 700$ & 7 & \textbf{0.694} & \underline{0.658} & 0.642 & 0.646 & 0.616 & 0.611 & 0.621 & 0.583 & 0.565\\
\cmidrule(lr){1-11}
All & 29 & \textbf{0.742} & \underline{0.738} & 0.712 & 0.719 & 0.675 & 0.682 & 0.677 & 0.635 & 0.650\\
\midrule
Avg.\ rank & 29 & \underline{3.086} & \textbf{2.966} & 4.293 & 4.500 & 5.121 & 5.914 & 6.310 & 6.810 & 6.000\\
\bottomrule
\end{tabular*}
\caption{Average accuracy by series length $L$ and average rank over all datasets on (a) 128 UCR and (b) 29 UEA datasets.}
\label{tab:len}
\end{table*}

%% file: tables/table_abl6.tex
\begin{table}[t]
\centering
\footnotesize
\setlength{\tabcolsep}{3.2pt}
\begin{tabular}{@{}lccccc@{}}
\toprule
Dataset & \method & w/o $\Views$ & $g$ only & w/o $h_E$ & w/o $h_V$\\
\midrule
PEMS-SF & \textbf{0.919} & \underline{0.850} & 0.798 & 0.838 & 0.838\\
SCP2 & \underline{0.594} & 0.506 & 0.561 & 0.539 & \textbf{0.633}\\
Ethanol & \textbf{0.399} & 0.262 & 0.327 & 0.388 & \underline{0.392}\\
Worms & \textbf{0.831} & 0.740 & 0.714 & \underline{0.779} & 0.714\\
Ham & \textbf{0.762} & \underline{0.743} & 0.733 & 0.724 & \textbf{0.762}\\
FruitFlies & \textbf{0.932} & 0.914 & \underline{0.925} & 0.913 & 0.913\\
\midrule
Avg.\ ACC & \textbf{0.740} & 0.669 & 0.676 & 0.697 & \underline{0.709}\\
Avg.\ rank & \textbf{1.250} & 3.500 & 3.750 & 3.667 & \underline{2.833}\\
\bottomrule
\end{tabular}
\caption{Ablation of \method{}.}
\label{tab:ablation}
\end{table}

%% file: sections/related_work.tex
\section{Related Work}
\label{sec:related}

\paragraph{Contrastive learning for time series.}
Self-supervised time series representations are commonly learned by contrasting pairs built from temporal neighborhoods~\cite{franceschi2019tloss,tonekaboni2021tnc}, weak and strong augmentations~\cite{eldele2021tstcc}, or hierarchically over instances and timestamps~\cite{yue2022ts2vec,fraikin2024trep}; several methods contrast in or across the frequency domain~\cite{woo2022cost,yang2022btsf,zhang2022tfc,liu2026facl} or combine raw, differenced and spectral views~\cite{oh2025multiview}.
These methods fix the domain of contrast for all datasets, and InfoTS~\cite{luo2023infots} and AutoTCL~\cite{zheng2024autotcl} adapt only the augmentations, although the best input representation differs across datasets even in supervised classification~\cite{lo2024selfrocket}; \method{} selects it per dataset together with all other components.

\paragraph{Automated contrastive learning.}
AutoCL~\cite{jing2024autocl} searches augmentation, embedding transformation, pair construction and loss with reinforcement learning, and SelfAugment~\cite{reed2021selfaugment} searches image augmentation policies, both with many pre-training runs on every target, whereas \method{} transfers preferences learned once on source datasets.

\paragraph{Zero-shot AutoML and performance prediction.}
Defaults and portfolios learned on many datasets~\cite{pfisterer2021defaults,feurer2022autosklearn2} and zero-shot hyperparameter and model selection~\cite{winkelmolen2020zeroshot,ozturk2022zeroshot} avoid searching on a new dataset.
In neural architecture search, performance predictors rank architectures without training them~\cite{dudziak2020brpnas}, and task-conditioned predictors learn a dataset embedding jointly with the predictor~\cite{lee2021metad2a,wu2024autoctspp}; T-CLSC instead uses the descriptor only to weight sources and gate views.

%% file: sections/conclusion.tex
\section{Conclusion}
\label{sec:conclusion}

We presented \method{}, which adds an input-view dimension to the contrastive strategy space and transfers strategy preferences from source datasets through T-CLSC, which adjusts a shared ranking to each target dataset.
\method{} achieves the best average accuracy on 29 UEA datasets and five large-scale datasets and is competitive on 128 UCR datasets, with the largest gains on long series and large datasets; on the latter it also needs an order of magnitude fewer training iterations than per-dataset search.
Future work includes stronger augmentation for short series, cheaper target-side validation for small datasets, and extensions to forecasting and anomaly detection.

%% file: sections/supp_method.tex
\section{Strategy Space}
\label{supp:space}

\subsection{Gating and Pruning}
\label{supp:fields}

The base fields and their options are listed in Table~1 of the main paper.
In the encoding $\varphi_{\text{base}}$, binary fields use a single indicator and all other fields one indicator per level, which gives 116 dimensions.
The kernel size, pooling operator and adjacent-neighbor fields are active only when temporal or cross-scale contrast is on; otherwise they are fixed and encoded as all-zero.

We prune four regions in which pre-training fails consistently under our protocol:
(i) temperature 100;
(ii) InfoNCE with temperature 10;
(iii) triplet loss with temperature $\ge 10$;
(iv) triplet loss with Euclidean similarity, $\ell_2$ normalization and temperature $\ge 1$.
On an earlier catalog of strategies evaluated on 29 UEA datasets under the deployment protocol, the best strategy that survives pruning is on average only 0.006 less accurate than the best one overall (at most 0.055, on FaceDetection).

\subsection{Input Views}
\label{supp:views}

All views are deterministic per-sample transformations of $x\in\R^{L\times C}$ applied before pre-training:
\begin{itemize}
\item \textsf{raw}: the series itself.
\item \textsf{diff}: the series concatenated with its first difference along the channel dimension ($2C$ channels).
\item \textsf{psd}: per-channel log power spectrum (Hann window, DC component removed, pooled to at most 256 frequency bins); frequency plays the role of time.
\item \textsf{spec}: log short-time Fourier power with window $\approx L/8$ and half overlap, pooled to at most 16 bands per channel; bands become channels and frames become time steps.
\item \textsf{down2}, \textsf{down4}: piecewise aggregate approximation by a factor of 2 or 4.
\item \textsf{smooth}: centered moving average with window $\approx L/32$.
\item \textsf{hpass}: the series minus its centered moving average with window $\approx L/8$.
\item \textsf{cumsum}: cumulative sum of the mean-removed series.
\end{itemize}
After the transformation every channel is standardized with statistics of the training split, so no information flows from test to training data.

\section{Source Corpus}
\label{supp:corpus}

\subsection{Source Datasets}
\label{supp:sources}

The source pool contains 21 public datasets: ten from UEA (ArticularyWordRecognition, Cricket, ERing, EthanolConcentration, Handwriting, NATOPS, PEMS-SF, PhonemeSpectra, SelfRegulationSCP1 and UWaveGestureLibrary), seven from UCR (Adiac, CinCECGTorso, FordA, LargeKitchenAppliances, NonInvasiveFetalECGThorax1, SemgHandMovementCh2 and ShapesAll) and four others (PAMAP2, PTB-XL, Sleep-EDF (SC) and UniMiB-SHAR).
A target that is itself a source, or that is derived from the same recordings as a source (e.g., FordB for FordA or CricketX for Cricket), is evaluated leave-one-source-out, i.e., T-CLSC is retrained without that source.

\subsection{Task Slicing}
\label{supp:slicing}

Each source is sliced with the orthogonal array OA$(16,4^3)$ over three four-level factors:
the channel subset (four linearly spaced numbers of channels);
the number of training samples (four log-spaced levels, class-stratified with at least five samples per class);
and a contiguous within-instance time window (four lengths, all at least 50 time steps).
For univariate sources the channel factor is inactive.
Every slice keeps the original labels and is used with stratified 5-fold cross-validation for labeling.
The three sources whose shared-strategy profiles deviate most from the pool consensus contribute all 16 slices of the design and the remaining 18 sources contribute 8, which gives $3\times16+18\times8=192$ tasks.

\subsection{Labels}
\label{supp:labels}

For every task we evaluate the 30 shared strategies with two seeds and 20 task-specific random strategies with one seed, all under the deployment pre-training budget, and record the mean accuracy of stratified 5-fold cross-validation with the deployment SVM.
The \emph{floor} of a task is the cross-validation accuracy of a randomly initialized encoder; a run at or below the floor is marked as failed.
The view labels pair the four shared strategies with the highest mean standardized accuracy over the pool with each of the eight non-raw views ($192\times4\times8=6{,}144$ runs) and add one or two random non-raw views to each of four random strategies (1{,}445 runs).
After removing a few missing runs, the corpus contains 17{,}102 labels from 22{,}860 pre-training runs (9{,}513 base labels, 5{,}758 second seeds and 7{,}589 view labels).

\subsection{Preference Decomposition in Figure 2}
\label{supp:decomp}
For Figure 2(a), the labels of every task are centered, with failed runs set to the floor of the task.
The tasks of each source are split into two halves (alternately after sorting by name), and on each half a ridge regression ($\alpha=1$) of the centered labels on the strategy encoding $\varphi(s)$ gives, for every field, the effect of each of its levels, centered over the levels.
With $a_j$ and $b_j$ the effects estimated on the two halves of source $j$ and $\bar a,\bar b$ their means over the $J$ sources, the shared variance of a field is the mean over its levels of $\bar a\,\bar b$ and the dataset-specific variance is the mean of $(a_j-\bar a)(b_j-\bar b)$ multiplied by $J/(J-1)$; since the two halves have independent noise, these cross products remove the estimation noise.
The variances of the fields of a dimension are added, and the bars show their square roots.
For Figure 2(b), the accuracy change of each view twin relative to its raw base is averaged over the bases within a task and then over the tasks of a source; the standard error is computed over tasks.

\section{T-CLSC Training}
\label{supp:comparator}

The Shared Strategy Ranker $g$ of each member is a two-layer MLP embedding of width 128 followed by a two-layer scoring head.
Training pairs are all ordered pairs of labeled strategies within a task, weighted by the noise-aware pair weights of the main paper, plus pairs involving one failed strategy (weight $0.25$) and twin pairs (total weight per task four times that of the ordinary pairs).
Mini-batches contain four tasks with 64 pairs each, and the optimizer is Adam with learning rate $10^{-4}$.
For every task, 25\% of the labeled strategies are held out; training stops when the weighted pairwise accuracy on pairs involving held-out strategies has not improved for five epochs, with at most 40 epochs.
We train $M=10$ members with seeds $0,\dots,9$.

\paragraph{Dataset descriptor.}
The descriptor $e(\D)$ is computed from the training split only and has three blocks:
(i) $E_{\text{pt}}$, the mean window representation of a small TS2Vec encoder pre-trained on the training series;
(ii) $E_{\text{A}}$ (25 dimensions), the leave-one-out 1-NN accuracy that survives each of eleven transformations aligned with the strategy fields, ten label-free distortion statistics, and statistics of difficulty, scale and trend;
(iii) $E_{\text{V}}$ (17 dimensions), the view landmarks: the chance-normalized leave-one-out 1-NN accuracy of every view and its gain over \textsf{raw}.
Each block is standardized with statistics of the source tasks and scaled by the inverse square root of its dimension before concatenation, so that the three blocks contribute comparably to the cosine similarity of Eq.~(7).

\section{Hyperparameter Selection}
\label{supp:hparams}

The hyperparameters of the task-aware terms are selected jointly on the grid
$\alpha_w\in\{1,10,100\}$,
$\tau\in\{0.05,0.1,0.2,0.5,1\}$,
$\gamma_E\in\{0,0.5,1,2,4\}$,
$\alpha_V\in\{1,10,10^2,10^3\}$ and
$\gamma_V\in\{0,0.5,1,1.5,2,3\}$
by the inner leave-one-source-out loop described in the main paper.

\section{Deployment Algorithm}
\label{supp:deploy}

Algorithm~\ref{alg:deploy} summarizes the online procedure.

\begin{algorithm}[t]
\caption{\method{} deployment on a target dataset}
\label{alg:deploy}
\begin{algorithmic}[1]
\Require training split $(X^{tr},y^{tr})$; members $\{g_m\}_{m=1}^{M}$; experts $\{w_j^{(m)},c_j^{(m)}\}$; $\beta$; $\Theta$; default $s_{\text{def}}$
\If{$N^{tr}<30$} \Return encoders of $s_{\text{def}}$ trained with seeds $\{0,1,2\}$ \EndIf
\State $e(\D)\gets$ descriptor of $(X^{tr},y^{tr})$; \ $\tilde\pi\gets$ centered similarity weights
\State $\mathcal{K}\gets K_s$ uniform samples from $\Sp$; standardize each $g_m$ on $\mathcal{K}$
\State $\mathcal{U}\gets\emptyset$
\For{searcher $q\in\{\bar F,F_1,\dots,F_5\}$}
  \For{fitness $\in\{F,\,g\}$ \Comment{full score; Shared Strategy Ranker alone}}
    \State $P\gets$ top-$K_p$ of $\mathcal{K}$ under $q$
    \For{$i=1,\dots,10$} \State $P\gets$ top-$K_p$ of $P\cup\textsc{Offspring}(P)$ under $q$ \EndFor
    \State $\mathcal{U}\gets\mathcal{U}\cup\text{top-2}(P)$
  \EndFor
\EndFor
\State $\mathrm{CV}(s)\gets$ 3-fold CV accuracy on $(X^{tr},y^{tr})$ for $s\in\mathcal{U}\cup\{s_{\text{def}}\}$
\State $\hat s\gets\argmax_{s\in\mathcal{U}}\mathrm{CV}(s)$ (ties by $\bar F$); \textbf{if} $\mathrm{CV}(s_{\text{def}})>\mathrm{CV}(\hat s)$ \textbf{then} $\hat s\gets s_{\text{def}}$
\State \Return encoders of $\hat s$ trained on $X^{tr}$ with seeds $\{0,1,2\}$ (representations concatenated)
\end{algorithmic}
\end{algorithm}

\section{Additional Results}
\label{supp:results}

\subsection{Ablation Details}
\label{supp:abl}
On SCP2, the variant w/o $h_V$ selects a strategy with slightly lower training-split cross-validation accuracy than \method{} (0.550 vs.\ 0.560) that is correct on seven more of the 180 test series; on Ham, both select strategies of equal test accuracy.

\subsection{Jointly Learned Dataset Embeddings}
\label{supp:embed}
In a pilot study on an earlier version of our corpus with 17 sources, we trained a comparator that encodes the window representations of each task with a Set Transformer and concatenates the result with the strategy encoding, as in task-conditioned performance predictors~\cite{lee2021metad2a,wu2024autoctspp}.
On the training sources the comparator relies on the embedding: replacing each task's embedding with that of another source lowers the pairwise accuracy on pairs of usable strategies from 0.809 to 0.730, close to the 0.714 of the same comparator trained without an embedding.
On held-out sources, however, the embedding brings no significant gain in top-3 regret, i.e., the accuracy lost on a second seed when the best of the comparator's three highest-ranked shared strategies on the first seed is chosen instead of the best of all 30, over the comparator without it (0.0120 vs.\ 0.0144, $p=0.65$), and replacing it changes the regret by only 0.005 ($p=0.09$).
The embedding thus distinguishes the sources it was trained on but carries little that transfers to a new dataset.

\section{Proof of Proposition 1}
\label{supp:proof}

\paragraph{(i)} Since $\sigma(-x)=1-\sigma(x)$, $P(s_b\succ s_a\mid\D)=\sigma\big(F(s_b\mid\D)-F(s_a\mid\D)\big)=1-P(s_a\succ s_b\mid\D)$.
Moreover $P(s_a\succ s_b\mid\D)\ge\tfrac12$ if and only if $F(s_a\mid\D)\ge F(s_b\mid\D)$, so the induced preference is the order of the real numbers $F(\cdot\mid\D)$ and is therefore transitive.

\paragraph{(ii)} If $\pi(\D)$ is uniform, then $\tilde\pi_j(\D)=\pi_j(\D)-1/J=0$ for all $j$, and Eq.~(8) gives $h_E(s\mid\D)=0$.
If $\tilde E_{\text{V}}(\D)=0$, then $o(v)\,\tilde E_{\text{V}}(\D)^\top=0$ and Eq.~(9) gives $h_V(s\mid\D)=0$.
Hence Eq.~(4) reduces to $F(s\mid\D)=g(\varphi(s))$ for every strategy $s$, independently of $\gamma_E$ and $\gamma_V$.
The same holds for every member and therefore for the ensemble score.

\section{Large-Scale Datasets}
\label{supp:ext}
For the three MONSTER datasets~\cite{dempster2025monster} (Opportunity, CornellWhale and FruitFlies), the test set is fold 0 of the predefined splits.
Sleep-EDF (ST)~\cite{kemp2000sleepedf} is split by subject and Chapman~\cite{zheng2020chapman} is split stratified by class, with one fifth of the data held out for testing in both cases.